\documentclass{article}
\usepackage{iftex}
\ifPDFTeX
  \usepackage[utf8]{inputenc}
\fi
\usepackage[T1]{fontenc}

\PassOptionsToPackage{numbers}{natbib}
\usepackage{genai4health_2026}
\usepackage{hyperref}
\usepackage{url}
\usepackage{booktabs}
\usepackage{amsmath,amssymb}
\usepackage{graphicx}
\hypersetup{hidelinks}

\usepackage[utf8]{inputenc} 
\usepackage[T1]{fontenc}    
\usepackage{hyperref}       
\usepackage{url}            
\usepackage{booktabs}       
\usepackage{amsfonts}       
\usepackage{nicefrac}       
\usepackage{microtype}      
\usepackage{xcolor}         

\title{Seeing Is Not Knowing: Evaluating the Fidelity of Spatial Gene Expression Prediction from Histopathology Images}

\author{%
  Amritpal Singh\textsuperscript{1}\thanks{Corresponding author: \href{mailto:asing60@emory.edu}{\texttt{asing60@emory.edu}}.},
  Dharini Raghavan\textsuperscript{2},
  Bhakti Baheti\textsuperscript{3},
  Anant Madabhushi\textsuperscript{3} \\[0.5em]
  {\normalfont\small \textsuperscript{1}Department of Computer Science, Emory University, USA} \\[0.2em]
  {\normalfont\small \textsuperscript{2}School of Electrical and Computer Engineering, Georgia Institute of Technology, USA} \\[0.2em]
  {\normalfont\small \textsuperscript{3}Wallace H. Coulter Department of Biomedical Engineering,} \\
  {\normalfont\small Georgia Institute of Technology and Emory University, USA}
}

\begin{document}

\maketitle

\begin{abstract}
In computational pathology, deep learning methods, including multimodal foundation models, predict spatial gene expression from hematoxylin and eosin (H\&E) histopathology images.
However, the extent to which these cross-modal predictions preserve specimen-specific molecular variation and relationships among genes remains poorly characterized.
We investigate this question through mathematical analysis and an empirical evaluation of SEAL and STPath across 24 melanoma Visium samples.
We formalize image-based molecular recoverability through conditional prediction risk, separating uncertainty introduced by learned visual representations from uncertainty inherent in the image and acquisition setting.
We analytically demonstrate that a predictor recovering only tissue-compartment means can achieve a Pearson correlation of 0.90 when compartment identity explains 81\% of expression variance, despite recovering no within-compartment variation.
We develop a multidimensional framework for evaluating expression accuracy, spatial fidelity, and gene-network preservation in image-to-expression prediction.
We introduce within-compartment residual correlation and high-confidence molecular discordance as complementary evaluation criteria for assessing local molecular heterogeneity and predictive reliability.
To assess structural fidelity, we compare gene networks estimated from measured and predicted expression using a common bootstrap-consensus procedure.
Mean per-sample adjacency Jaccard overlap was 0.45 for SEAL and 0.54 for STPath.
At the cohort level, STPath recovered all 28 reference edges while retaining all 45 candidate gene pairs, demonstrating how complete edge recall can coexist with indiscriminate connectivity.
These findings support joint evaluation of expression accuracy, spatial specificity, and network selectivity.
See \url{https://github.com/Amritpal-001/SeeingIsNotKnowing}.
\end{abstract}

\section{Introduction}

Routine histology is one of the most scalable data sources in biomedicine. H\&E-stained slides encode tissue architecture, cellular morphology, stromal organization, immune infiltration, necrosis, and tumor growth patterns. Spatial transcriptomics (ST), in contrast, measures molecular programs while preserving tissue context \cite{stahl2016spatial}. Together, these modalities suggest an appealing goal: learn a model that maps routine histology to spatially resolved gene expression, enabling molecular profiling when transcriptomic assays are unavailable, expensive, destructive, or difficult to scale \cite{chelebian2025morphology,rajdeo2024multimodal,zahedi2024technical}.

Recent advances in computational pathology have enabled histology-to-expression prediction through convolutional neural networks \cite{he2020stnet,monjo2022deepspace,rahaman2023brstnet}, vision transformers and graph neural networks \cite{zeng2022hist2st,jia2023thitogene,zhu2025magnet,yang2024eggn,liu2024ressat,ganguly2024merge,wang2024m2ort}, and multimodal foundation models \cite{huang2025stpath,zhang2025spafoundation}. These architectures learn visual representations of cellular morphology, tissue organization, and spatial context to predict molecular profiles from histopathology images \cite{nonchev2025deepspot,kumar2024histospace,levyjurgenson2020cartography}. Paired morphology and ST are also used for representation learning \cite{lee2024pathomclip,hemker2026seal}, gene--morphology association \cite{ash2021imagecca}, spatial analysis \cite{hu2021spagcn}, and tumor-ecosystem profiling \cite{jiang2024meti,lapuente2024spotlight,schmauch2024miso}. Such models could support retrospective molecular analysis of pathology archives, spatial biomarker discovery, and molecularly informed tissue phenotyping. Quantitative features extracted from images are commonly used to train downstream models for clinical tasks such as cardiovascular risk assessment, cancer detection, and prognostication ~\cite{singhAbstract4147261Explainable2024, singh2026cardiomorph, raghavan2026remodeling, raghavan2026retoncomace, singh26a21554accOpportunisticHeart2026,raghavan2026cmdabstract, singhAIInformedRetinalBiomarkers2025, raghavanAbstract5078Sexspecific2026,paruchuri1249LymphocyteInfiltration2026,raghavan2026quality,singh2025lymphoma, singh2025spinaltb}. Recent studies have begun using features derived from predicted gene expression for biomarker discovery, outcome prediction, and treatment-benefit stratification \cite{hoang2023deeppt,li2026canvas,li2025autocell,baheti2026melanoma,rahaman2026rtog,rahaman2026chaarted,singh2026melanoma,singh2025lymphoma}.

The key concern is not whether histology contains molecularly relevant information. It clearly does. The concern is whether the task is being posed too strongly. H\&E captures downstream visual phenotype, whereas transcriptomics measures latent molecular activity. Their relationship is indirect, many-to-one, context-dependent, and shaped by the measurement process of the transcriptomic platform. A visually coherent tissue region may correspond to multiple plausible transcriptional states, and a transcriptional program may produce weak, delayed, or non-specific morphological signatures.

We therefore investigate how reliably learned image representations support specimen-specific molecular prediction and how the fidelity of image-to-expression mappings can be systematically evaluated across biological and acquisition settings. This question matters because a model can produce smooth, anatomically plausible, and statistically correlated molecular maps without recovering specimen-specific molecular state. Current benchmarks may therefore overestimate biological understanding by rewarding low-frequency tissue structure, cohort-specific priors, or platform-specific smoothing.

\noindent\textbf{Our contributions are threefold.}
\begin{enumerate}
    \item We formalize molecular recoverability from histopathology images through conditional prediction risk and characterize the relationship between representation-dependent and image-level uncertainty.
    \item We derive the contribution of tissue-compartment variation to aggregate prediction correlation and formulate evaluation criteria for expression, spatial, and structural fidelity.
    \item We compare gene networks inferred from measured expression and predictions from SEAL and STPath across 24 melanoma Visium samples, showing how high network density can inflate reference-edge recall.
\end{enumerate}

\section{Problem Formulation}

\subsection{Molecular Recoverability}
\paragraph{Partial identifiability of molecular state from morphology.}

The central limitation of H\&E-to-spatial-transcriptomics prediction is not simply limited training data or insufficient model capacity. Some molecular targets may retain uncertainty even when the image and acquisition setting are known. Let $X$ denote the available histology image, $Z$ the latent molecular state, and $M$ the acquisition setting, including image resolution and spatial-transcriptomics platform. The measured expression $Y$ is generated through a platform-specific observation model $p_M(Y\mid Z)$. For a square-integrable scalar target $T(Z)$, define the minimum population squared-error risk
\begin{equation}
R_T^* = \inf_f \mathbb{E}\!\left[(T(Z)-f(X,M))^2\right]
      = \mathbb{E}\!\left[\operatorname{Var}(T(Z)\mid X,M)\right].
\label{eq:target_recoverability}
\end{equation}
Exact image-based recovery requires $R_T^*=0$; if $R_T^*>0$, no predictor using only $(X,M)$ can recover that target without error almost surely. We use partial recoverability to describe settings in which some molecular summaries are recoverable while others retain conditional uncertainty. This operational definition concerns recovery of a specimen's target, rather than identifiability of parameters of a statistical model. Predicting the measured readout $Y$ is a different task: its conditional variance can also reflect assay noise and alignment error. A deterministic predictor is not inherently inconsistent with uncertainty; under squared loss it estimates a conditional mean, which need not equal the realized molecular state.

This ambiguity has biological origins. Morphology is a downstream phenotype of many interacting molecular processes. Similar glandular structures, stromal patterns, or immune-rich regions may reflect different transcriptional programs depending on tumor subtype, treatment history, ischemia, inflammation, or local microenvironment. Cellular composition is also mixed at the scale of both image patches and transcriptomic measurements. A patch may contain tumor cells, fibroblasts, endothelial cells, immune cells, and extracellular matrix, while a spatial transcriptomics spot may aggregate expression across multiple cell types. Fine-resolution and cell-aware methods impose aggregation, hierarchy, alignment, or deconvolution priors, but these do not make the latent allocation unique \cite{zhang2025histocell,chadoutaud2024scellst,nonchev2025deepspot2cell,hou2022st2cell,fu2025ghist,yan2025cuca,glettig2025henium,nishimura2026cpnn}. Finally, some molecular states alter protein activity, metabolism, or signaling without producing a distinctive H\&E phenotype.

For a fixed morphological representation $H=f(X)$, the law of total variance implies
\begin{equation}
\mathbb{E}\!\left[\operatorname{Var}(T(Z)\mid H,M)\right]
\geq
\mathbb{E}\!\left[\operatorname{Var}(T(Z)\mid X,M)\right].
\label{eq:representation_uncertainty}
\end{equation}
The gap measures the increase in minimum squared prediction error when the representation replaces the full image. Increasing encoder capacity, image resolution, or contextual coverage may resolve subtle morphological cues, motivating systematic evaluation of molecular recoverability across representations and acquisition scales.

\paragraph{Confounding can mimic biological inference.}

Models trained to predict molecular readouts from histology may learn associations that are predictive within a dataset but not biologically invariant. A gene program may correlate with tumor grade, tissue site, necrosis, immune infiltration, scanner type, staining protocol, or patient subgroup. A model may exploit these associated visual cues rather than learning a stable relationship between morphology and the molecular target.

This is particularly difficult to detect because the output is high-dimensional and spatially structured. A predicted expression map may look plausible because it aligns with tissue compartments, yet fail to recover specimen-specific deviations within those compartments. Recovering that tumor regions differ from stromal regions is not the same as recovering the molecular state of a particular tumor region.

\subsection{Cross-Modal Alignment and Distribution Shift}

Even when histology and spatial transcriptomics are paired, the samples are not perfect counterparts. A histology patch, a Visium spot, a Visium HD bin, and a Xenium transcript neighborhood represent different biological and measurement units. Alignment is affected by tissue deformation, sectioning differences, staining artifacts, registration error, local tissue loss, resolution mismatch, and platform-specific capture efficiency. Large paired resources improve scale but inherit these heterogeneous observation models \cite{jaume2024hest,chen2024stimage}.

This creates noisy supervision. A model may be trained as if an image patch and a molecular measurement correspond exactly, while the target actually summarizes a shifted, mixed, or partially overlapping tissue region. For spot-based platforms, the expression vector may represent a mixture of multiple cells and tissue structures. For imaging-based transcriptomics, measured transcripts may be spatially precise but limited to a targeted gene panel. Thus, the observed molecular target is not a complete ground-truth molecular image; it is a platform-specific observation of an underlying biological state.

Spatial transcriptomics platforms differ not only in resolution but also in what they make observable. Sequencing-based and imaging-based methods vary in spatial indexing, sensitivity, capture efficiency, transcript coverage, and segmentation requirements \cite{you2024comparison,cervilla2024platforms,marcosalas2025xenium,plummer2025touchstone}. These differences are best understood as changes in the observation model rather than interchangeable data formats.

\begin{figure}
    \centering
    \includegraphics[width=1\textwidth]{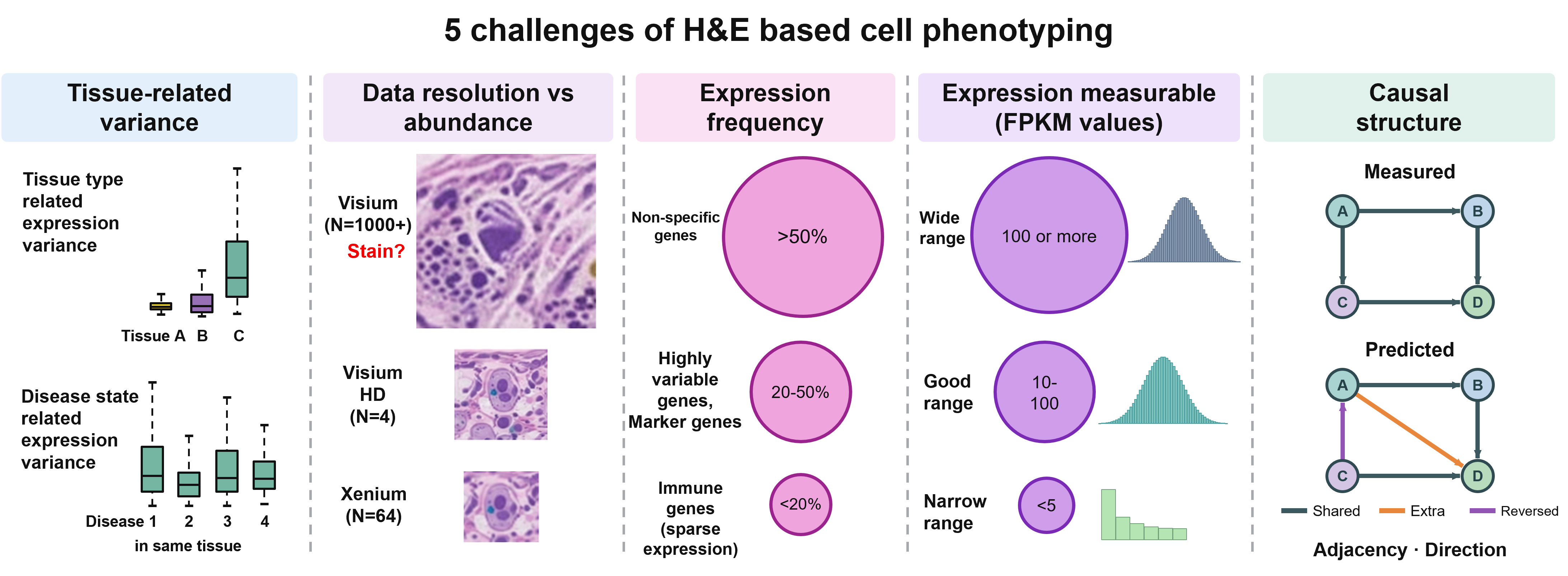}
    \caption{Conceptual factors that can limit histology-to-expression inference: biological heterogeneity, mismatch between image and assay sampling units, context-dependent expression prevalence, assay-dependent signal and noise, and discrepancies in inferred gene relationships.}
    \label{fig:challenges_overview}
\end{figure}

A model that performs well on Visium may owe much of its success to recovering smoothed regional expression programs. The same architecture evaluated on Xenium faces a different task: resolving finer spatial heterogeneity under limited gene coverage. Conversely, a model trained on targeted imaging-based transcriptomics may not generalize to whole-transcriptome spot-based measurements because the target distribution differs. Platform metadata, resolution, spot size, gene coverage, and registration uncertainty should therefore be explicit components of the modeling problem.

These alignment and observability limits become even more consequential when the model is generative, because the decoder is forced to fill in molecular information that may not be present in the image.

\subsection{Predictive Uncertainty}

Generative and image-prior models can produce smooth spatial outputs that resemble transcriptomic measurements \cite{bergenstrahle2022xfuse,park2025superst}. However, visual or distributional plausibility is not the same as biological correctness.

If morphology does not fully determine expression, a generative model can still synthesize a likely molecular pattern from training-set priors. Such a map may be anatomically aligned and consistent with average tissue biology, but wrong for the specific specimen. This is dangerous when the clinically relevant signal is a deviation from the expected pattern. For example, a model may learn that immune-related genes are enriched in lymphocyte-dense regions or that epithelial programs align with tumor glands. These relationships are useful, but they do not guarantee recovery of patient-specific immune activation, therapy-induced transcriptional states, or rare molecular subclones.

We propose high-confidence molecular discordance as an observable proxy for specimen-specific hallucination. Among predictions above a prespecified confidence threshold, we measure the fraction whose absolute error relative to matched expression exceeds a gene-specific, assay-aware tolerance. Setting confidence thresholds and error tolerances on development data enables comparisons across tissue compartments, molecular programs, and morphological neighborhoods.

When morphology is insufficient, a reliable model should express uncertainty, produce calibrated distributions, or defer molecular claims rather than generate overconfident maps. This is consistent with broader evidence that modern neural networks can be miscalibrated even when their predictive accuracy appears strong \cite{guo2017calibration}.

\section{Evaluation Framework}

\begin{figure}
    \centering
    \includegraphics[width=1\textwidth]{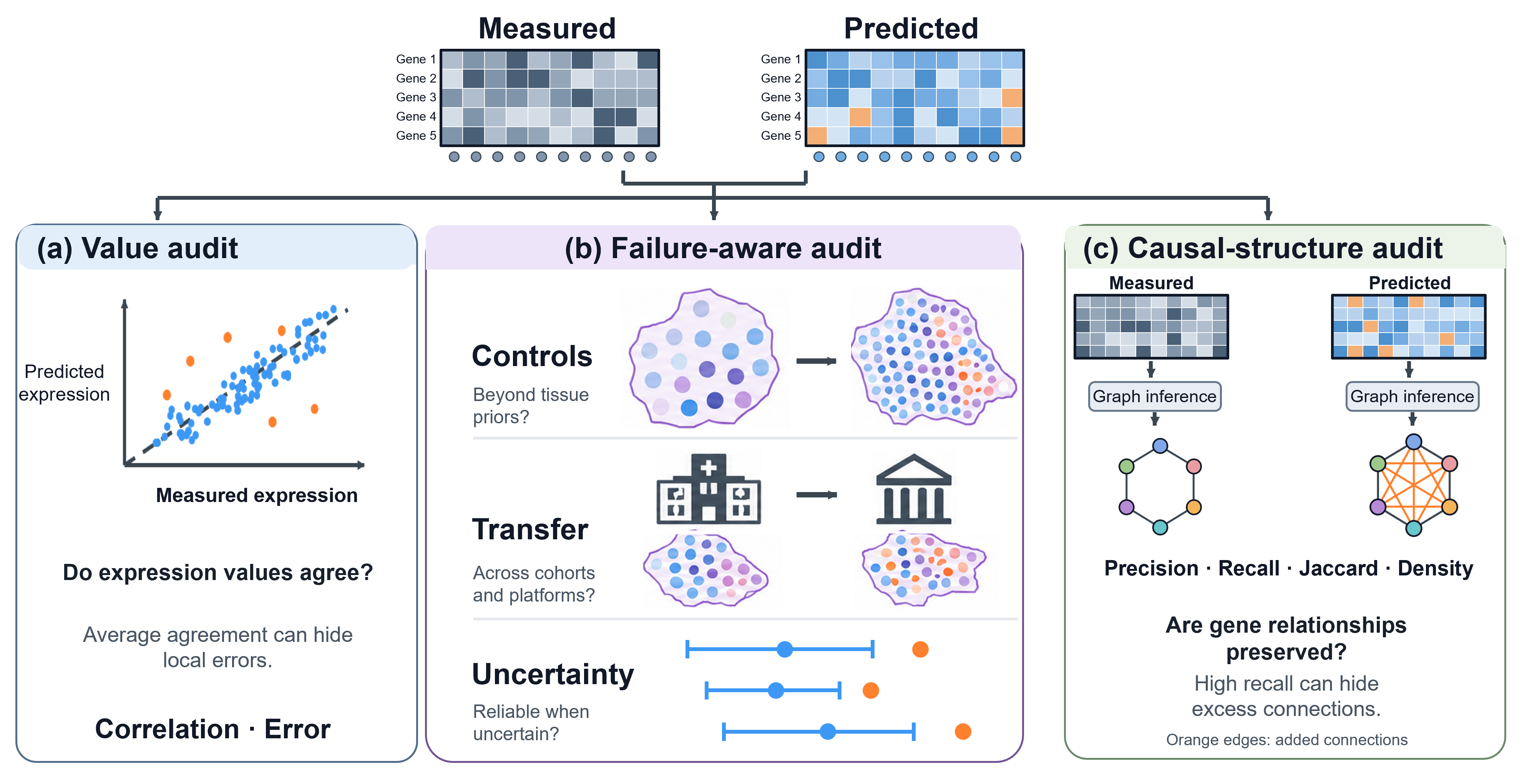}
    \caption{Evaluation framework for virtual spatial transcriptomics. (a) Value agreement assesses expression error and correlation. (b) Proposed controls test spatial fidelity beyond tissue priors, transfer across cohorts and platforms, and uncertainty calibration. (c) Structural consistency compares gene-network estimates from measured and predicted expression using precision, recall, Jaccard overlap, and graph density.}
    \label{fig:heterogeneity}
\end{figure}

We distinguish three dimensions of fidelity (Figure~\ref{fig:heterogeneity}).
\textbf{Expression fidelity} measures agreement between predicted and measured values for each gene at matched spots, using correlation and prediction error.
\textbf{Spatial fidelity} asks whether predictions recover local variation within tissue compartments. One test compares within-compartment residuals against spatially smoothed baselines.
\textbf{Structural fidelity} asks which relationships among genes persist when predicted expression replaces measured ST in a downstream analysis.

\subsection{Standard metrics reward shortcuts}

Shortcuts that do not require specimen-specific molecular inference can make performance appear better when assessed using gene-wise correlation, mean squared error, structural similarity, and related spatial metrics. First, models can exploit spatial autocorrelation: nearby transcriptomic measurements are often similar, and many genes vary smoothly across tissue compartments. Second, models can exploit tissue-compartment priors: if a gene is consistently higher in tumor, stroma, necrosis, or immune-rich regions, a model that segments compartments can appear molecularly accurate. Third, models can exploit cohort-specific correlations: if tissue patterns, molecular programs, and clinical features co-occur in a training cohort, a model may internalize these relationships and fail externally.

Recent benchmarking work has begun to expose this issue by evaluating multiple histology-to-expression methods across spatial transcriptomics datasets and external validation settings \cite{wang2025benchmark}. However, most evaluation pipelines still emphasize average predictive accuracy rather than whether a model exceeds trivial spatial, compartmental, or cohort priors. For example, Wang et al.~\cite{wang2025benchmark} report limited transfer from HER2+ ST to Visium-HER2+ for most evaluated methods, with HisToGene an exception. These shortcuts may capture real associations, but standard metrics often fail to distinguish shortcut-based prediction from robust morpho-molecular inference. This cross-platform performance gap motivates explicit evaluation of robustness to changes in acquisition and spatial resolution. 

Consider a gene whose expression at a tissue spot is $Y=\mu_C+\epsilon$, where $\mu_C=\mathbb{E}[Y\mid C]$ is the mean expression for tissue compartment $C$ and $\epsilon$ captures within-compartment variation. Since $\mathbb{E}[\epsilon\mid C]=0$, a predictor that recovers only the compartment means achieves
\begin{equation}
\operatorname{Corr}(Y,\mu_C)
=\sqrt{\frac{\operatorname{Var}(\mu_C)}{\operatorname{Var}(Y)}}
\quad \text{for } \operatorname{Var}(\mu_C)>0.
\label{eq:compartment_correlation}
\end{equation}
For example, if compartment identity explains $81\%$ of expression variance, this predictor achieves a Pearson correlation of $0.90$ while assigning identical expression values to all spots within each compartment. This motivates quantifying molecular variation recovered beyond compartment identity.

\subsection{Proposed failure-aware evaluation protocols}

We propose three complementary tests for expression and spatial fidelity (Appendix~\ref{app:protocols}). First, compare within-compartment residuals against baselines fitted on separate patients. Second, assess transfer across cohorts and platforms using a shared gene set. Third, test uncertainty calibration in regions selected for similar morphology before examining their expression. The empirical analysis in Sections~\ref{subsec:methods} and~\ref{sec:results} addresses structural fidelity.

For gene $g$ and spot $i$ in histologically defined compartment $c_i$, we define the within-compartment residual correlation for the first test as
\begin{equation}
\rho_g^{\mathrm{res}} =
\operatorname{Corr}_{i}\!\left(
y_{ig}-\bar{y}_{c_i g},\,
\hat{y}_{ig}-\overline{\hat{y}}_{c_i g}
\right).
\label{eq:residual_correlation}
\end{equation}
We compute compartment means separately for measured and predicted expression within each section during scoring. Reporting residual and conventional correlations together distinguishes recovery of broad tissue composition from recovery of local molecular heterogeneity. When either residual has zero variance, we flag the correlation as undefined and report residual error.

Together, these tests shift evaluation from asking ``Can the model produce a plausible expression map?'' to asking ``Can the model distinguish recoverable molecular signal from uncertainty, smoothing, and dataset priors?''

\section{Experimental Methods}
\label{subsec:methods}
\subsection{Structural fidelity of gene networks}
\label{sec:structural_consistency}

\begin{figure}[t]
    \centering
    \includegraphics[width=0.74\textwidth]{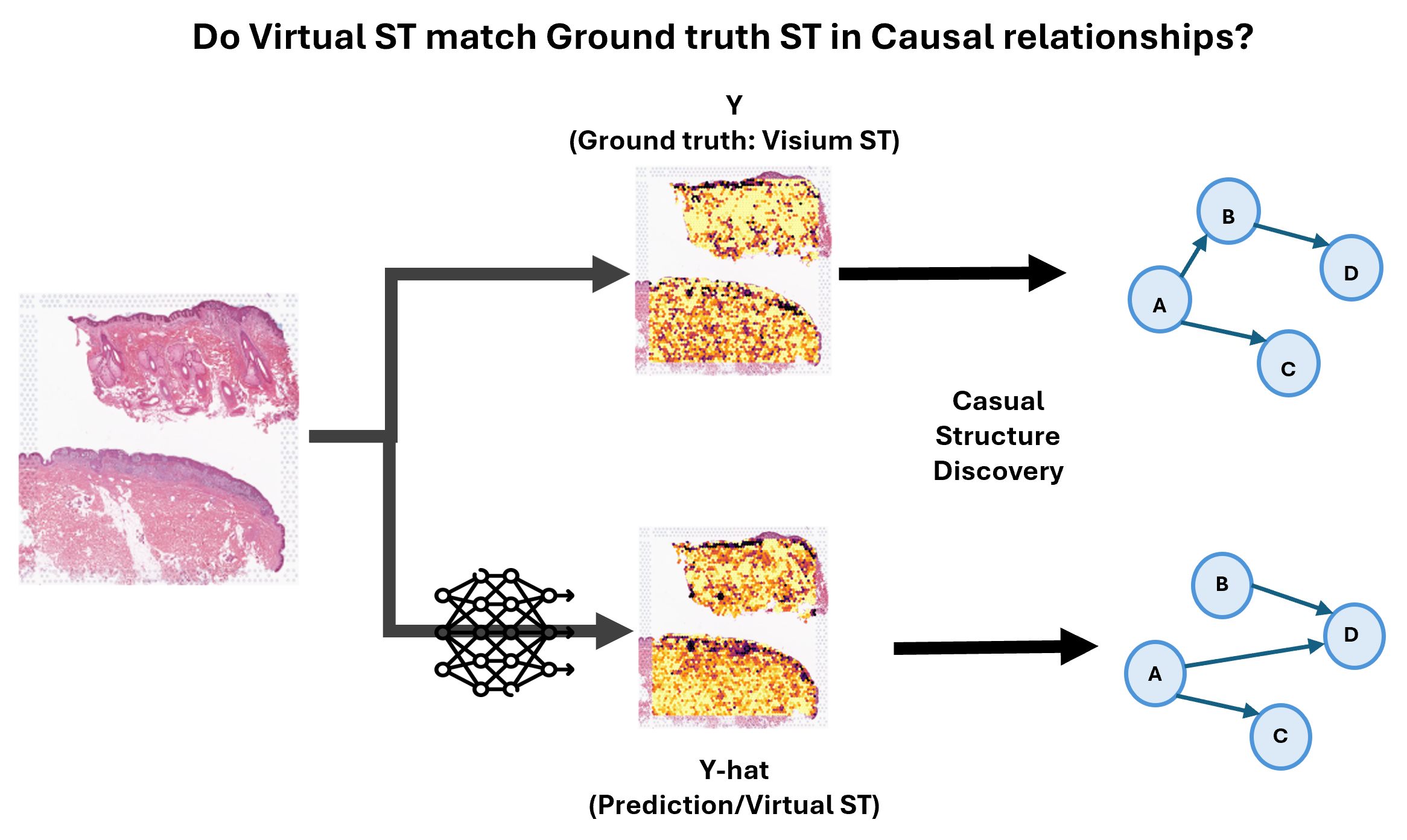}
    \caption{Overview of the structural-fidelity evaluation. The same causal-discovery pipeline is applied to measured and virtual ST expression, after which the recovered graphs are compared by adjacency and orientation. The arrows denote inferred directions. The measured assay provides a reference for expression, while the causal relationships remain unknown.}
    \label{fig:overview}
\end{figure}

Gene-wise accuracy does not directly assess whether predicted expression preserves relationships used by downstream network analyses. For example, two genes can each follow a broad tumor--stroma gradient while their association within tumor regions differs between measured and predicted expression. We therefore compare graphs estimated from measured and predicted expression using the same gene panel, preprocessing, graph-estimation procedure, and edge-retention rules. Figure~\ref{fig:overview} illustrates the comparison. We use the graph estimated from measured expression as a reference. Disagreement can reflect prediction differences, reference-estimation uncertainty, or both.

\paragraph{Data and prediction models.}
We analyze 24 melanoma 10x Visium samples with measured log1p-normalized expression, spatial coordinates, and paired predictions from two virtual ST models, SEAL \cite{hemker2026seal} and STPath \cite{huang2025stpath}. SEAL uses spatial expression-aligned representation learning to adapt pathology vision encoders using paired histology and gene expression data. STPath uses a generative foundation model that integrates whole-slide histopathology images and spatial transcriptomics. We evaluate structural fidelity across these two multimodal learning approaches using the same graph-estimation procedure.
Predictions are aligned with measured expression (GT) at the same tissue spots and restricted to genes shared across GT, SEAL, and STPath. We select ten genes by their average within-sample variance ranks across the cohort (Appendix~\ref{app:details}), giving 45 unordered gene pairs. Gene expression is $z$-scored within each sample before graph estimation. Table~\ref{tab:experimental_configuration} in Appendix~\ref{app:details} summarizes the experimental configuration.

\paragraph{Bootstrap-consensus graph estimation.}
For each sample and source $s\in\{\mathrm{GT},\mathrm{SEAL},\mathrm{STPath}\}$, we run Greedy Equivalence Search (GES) with Bayesian information criterion (BIC) scoring \cite{chickering2002optimal} on bootstrap resamples of tissue spots. For each gene pair, adjacency frequency is defined as the fraction of bootstrap graphs in which the pair is connected, and orientation is assigned by majority vote across retained occurrences. Edges are retained when adjacency frequency is at least $0.5$ and the corresponding Pearson-correlation $p$-value passes Benjamini-Hochberg correction at $q<0.05$. The primary analysis uses $B{=}500$ bootstraps. We repeat the analysis with $B{=}50$ to assess stability.

\paragraph{Permutation-null baseline.}
We independently permute spot order within each GT gene. This preserves each gene's marginal distribution while disrupting spot-level relationships between genes. The identical graph-estimation and aggregation procedure is then applied to the permuted data.

\subsection{Structural agreement and graph density}
We assess adjacency precision, recall, and Jaccard overlap alongside graph density. Precision is the fraction of predicted edges present in the reference. Recall is the fraction of reference edges recovered by the model.
For each sample, we compare the predicted edge set $E_{\mathrm{model}}$ with the measured-expression edge set $E_{\mathrm{GT}}$ using
\[
\mathrm{Jaccard}=\frac{|E_{\mathrm{model}}\cap E_{\mathrm{GT}}|}{|E_{\mathrm{model}}\cup E_{\mathrm{GT}}|}.
\]
We assess orientation agreement among edges shared by the model and GT. We report the mean and standard deviation of each agreement metric across the 24 samples.

For each source, we also construct a cohort-consensus graph by retaining a pair if it appears in at least 12 of the 24 sample graphs. We count retained and shared edges in these graphs separately from the per-sample scores. Graph density is the fraction of the 45 candidate pairs retained.

\section{Results}
\label{sec:results}

\subsection{Quantitative Evaluation of Network Fidelity}
The permutation-null analysis retained no edges, giving Jaccard and recall of $0.00$. Across samples, SEAL achieved mean precision $0.58\pm0.09$, recall $0.67\pm0.09$, and Jaccard $0.45\pm0.08$. STPath achieved precision $0.61\pm0.09$, recall $0.84\pm0.09$, and Jaccard $0.54\pm0.08$ (Table~\ref{tab:cohort_agreement}).

\subsection{Edge Recovery and Network Density}
The cohort-level GT graph retained 28 of 45 possible gene pairs. SEAL retained 38 pairs, of which 24 were shared with GT. STPath retained all 45 pairs, recovering every reference edge while also including all 17 pairs absent from the reference. Its cohort-level recall was therefore complete, even though its mean per-sample recall was 0.84. The two summaries answer different questions. A pair can occur in at least half the samples for each source without appearing in the same samples for both sources.

\subsection{Directional Agreement Across Prediction Models}
Mean orientation agreement was $0.40\pm0.19$ for SEAL and $0.43\pm0.17$ for STPath. These values describe agreement between the directions assigned by the graph estimator. Appendix~\ref{app:details} summarizes the sensitivity analysis.

\begin{table}[htbp]
\centering
\caption{Structural agreement between predicted and measured expression for a panel of 10 genes with 45 possible unordered gene pairs. Retained and shared-edge counts refer to cohort-consensus graphs. Precision, recall, Jaccard overlap, and orientation agreement are computed separately for each sample against its corresponding measured-expression reference graph and reported as mean $\pm$ standard deviation across 24 samples. GT denotes measured expression. NULL denotes the gene-wise permutation control.}
\label{tab:cohort_agreement}
\resizebox{\textwidth}{!}{%
\begin{tabular}{lrrrrrr}
\toprule
Source & Retained edges & Shared w/ GT & Precision & Recall & Jaccard & Orientation agreement \\
\midrule
GT (reference) & 28 & - & - & - & - & - \\
SEAL   & 38 & 24 & 0.58 $\pm$ 0.09 & 0.67 $\pm$ 0.09 & 0.45 $\pm$ 0.08 & 0.40 $\pm$ 0.19 \\
STPath & 45 & 28 & 0.61 $\pm$ 0.09 & 0.84 $\pm$ 0.09 & 0.54 $\pm$ 0.08 & 0.43 $\pm$ 0.17 \\
NULL   & 0  & 0  & - & 0.00 $\pm$ 0.00 & 0.00 $\pm$ 0.00 & - \\
\bottomrule
\end{tabular}%
}
\end{table}

\section{Discussion and Limitations}

These findings motivate structural consistency as a complementary evaluation criterion when virtual transcriptomics is intended for network-level interpretation. In the cohort graph, SEAL retained 14 of the 17 pairs absent from the reference and STPath retained all 17. Both graphs therefore excluded few candidate pairs, despite the difference in recall. The permutation control yielded an empty graph, so it cannot establish whether the observed overlap exceeds what would be expected from a graph of the same density.

The three dimensions of fidelity can diverge. For example, applying the same permutation of spots to every gene would preserve the relationships among genes while relocating expression values within the tissue. This differs from our gene-wise permutation control, which disrupts those relationships. Network agreement alone therefore cannot establish that the right molecular signal was placed at the right location.

\subsection{When is imputed expression useful?}
Imputed expression can be valuable even when it does not reconstruct each specimen's molecular state. Conditional means, gene-program summaries, and molecularly supervised representations may support prediction or stratification without accurate spot-level expression recovery. These uses should be evaluated against their intended endpoints. A biomarker claim requires independent endpoint validation and comparison with histology-only and relevant clinical baselines, whereas a molecular-reconstruction claim requires matched expression fidelity. Success on a downstream endpoint supports that use but does not, by itself, validate every imputed gene value or inferred network.

\paragraph{Limitations.}
The analysis covers two models, one melanoma cohort and a small gene panel selected across the samples under study. The graph estimates depend on the selected genes and the edge-retention rules. A pair absent from the measured-expression graph may still have a biological relationship, and agreement on edge direction does not establish causality. The analysis leaves open whether either model recovers within-compartment variation, transfers across platforms, or provides calibrated uncertainty. These questions motivate future benchmarking on independent cohorts.

\subsection{Design principles for future multimodal foundation models}

\textbf{Predict distributions, not only point estimates.} Since multiple molecular states may be compatible with the same morphology, models should estimate predictive distributions, confidence intervals, or calibrated uncertainty.

\textbf{Model alignment as uncertain.} Cross-modal correspondence should not be assumed exact. Objectives should account for registration error, resolution mismatch, tissue deformation, spot-level mixtures, and platform-specific sampling.

\textbf{Separate tissue structure from molecular specificity.} Models should be evaluated on whether they recover molecular variation beyond coarse tissue compartments. Smoothing and compartment-average baselines should become standard.

\textbf{Treat platform metadata as part of the task.} Visium, Visium HD, Xenium, and related platforms observe different aspects of biology. Foundation models should condition on spatial resolution, gene coverage, capture efficiency, and measurement noise rather than assuming a universal target space.

\textbf{Distinguish plausibility from correctness.} Generative outputs should be assessed by specimen-specific fidelity, calibration, and robustness under distribution shift, not only realism.

\textbf{Make failure modes first-class benchmarks.} Evaluation should include cross-cohort testing, subgroup analysis, ambiguous-region analysis, and negative controls. These are especially important in biomedical foundation models, where strong average performance may conceal clinically meaningful failures.

\section{Conclusion}

Routine histology contains rich biological information, but the extent to which it determines spatial molecular state depends on the target and acquisition setting. In 24 melanoma Visium samples, both models showed partial agreement with measured-expression networks. At the cohort level, STPath recovered all reference edges by retaining every candidate pair. For applications that rely on gene networks, evaluation should therefore measure which relationships a model excludes as well as which it recovers. Progress should be measured not only by higher gene-wise correlation, but by the ability to distinguish true morpho-molecular signal from ambiguity, platform effects, spatial smoothing, and dataset priors.

\newpage

\appendix
 
\section{Experimental Configuration, Gene Panel and Sensitivity Analysis}
\label{app:details}

\begin{table}[htbp]
\centering
\caption{Experimental configuration for the comparison of gene networks inferred from measured and predicted spatial expression.}
\label{tab:experimental_configuration}
\small
\begin{tabular}{@{}p{0.34\linewidth}p{0.61\linewidth}@{}}
\toprule
\textbf{Parameter} & \textbf{Configuration} \\
\midrule
Tissue and platform & Melanoma, 10x Visium \\
Sample count & 24 tissue samples \\
Prediction models & SEAL and STPath \\
Primary gene panel & 10 genes, yielding 45 unordered gene pairs \\
Preprocessing & \texttt{log1p}-normalized measured expression and within-sample $z$-scoring of each gene for all sources \\
Graph estimation & Greedy Equivalence Search with BIC scoring \\
Spot bootstraps & 500 per sample and source in the primary analysis, 50 in the sensitivity analysis \\
Edge retention & Bootstrap adjacency frequency $\geq 0.5$ and Benjamini--Hochberg adjusted $q<0.05$ for Pearson correlation \\
Cohort consensus & Edge retained in at least 12 of 24 sample graphs \\
Negative control & Independent permutation of spot order within each measured gene \\
\bottomrule
\end{tabular}
\end{table}

\paragraph{Gene panel.}
To keep graph estimation tractable and consistent across samples, we use a cross-sample high-variance panel of $N{=}10$ genes. For each sample, genes are ranked by expression variance across spots; ranks are then averaged across samples, and the ten highest-ranked genes present in all three sources are retained: S100A14, COL1A2, S100A8, TRIM29, S100A9, SLC2A1, CLTB, LCE1C, COL6A3, and AEBP1.

\paragraph{Sensitivity to bootstrap count and panel size.}
Repeating the analysis with $B{=}50$ instead of $B{=}500$ bootstraps produced only small changes in Jaccard and orientation agreement, while the permutation-null graph remained empty. A similar pattern of partial adjacency agreement was observed when the gene panel was expanded to 20 and 50 genes.

\section{Proposed Tests of Expression and Spatial Fidelity}
\label{app:protocols}

\paragraph{Controls and residual signal.}
Separate patients before constructing patches or selecting genes, keeping all sections from each patient in one partition. Compare models with training-derived gene means, histology-defined compartment means, and nearest-neighbor transfer from training images using a frozen encoder. Fit all baselines and select smoothing bandwidths without test expression. Smooth baseline predictions over test coordinates when spatial controls are desired. Interpolation from measured expression on the test slide is a different, partially observed task and must be reported separately. Report raw expression error alongside within-compartment residual performance; the latter removes compartment means from measured and predicted expression separately during scoring. Improvement should be assessed against a baseline selected on validation data using paired patient-level uncertainty estimates, rather than spot-level significance tests.

\paragraph{External-cohort and platform stress tests.}
Fix preprocessing and model selection before external evaluation. Report internal and external performance separately. Cross-platform comparisons should use a declared shared gene set and comparable spatial aggregation where feasible, while retaining platform-native results as distinct tasks. Changes in cohort, assay, and resolution must be documented; a transfer gap alone does not identify which change caused it.

\paragraph{Uncertainty under morphological ambiguity.}
Freeze the morphology encoder, distance metric, and neighborhood thresholds using development data. Select test neighborhoods from images alone, within prespecified tissue and acquisition strata, before examining test expression. Report expression dispersion, interval coverage and width, and error as a function of retained prediction fraction on the complete prespecified set. Expression-discordant subsets may be examined secondarily but should not define the primary calibration population. Higher uncertainty is useful only when it is calibrated and informative about error; similarity in the chosen representation is not a proof of missing information in the full image.

\end{document}